\documentclass[10pt,twocolumn,letterpaper]{article}

\usepackage[pagenumbers]{cvpr} 

\usepackage{tikz}
\usetikzlibrary{positioning,arrows.meta}
\usepackage{multirow}

\newcommand{\ours}{ChrestoMed}
\newcommand{\ci}[2]{{\footnotesize[#1,\,#2]}}


\definecolor{cvprblue}{rgb}{0.21,0.49,0.74}
\usepackage[pagebackref,breaklinks,colorlinks,allcolors=cvprblue]{hyperref}

\def\confName{CVPR}
\def\confYear{2027}

\title{\ours{}: Designing the Dataset to train a 2B Vision-Language Model for the MMBU Challenge}

\author{%
  Aliaksei Kaliutau\\
  Monodromy Labs / UK\\
  {\tt\small \href{mailto:aliaksei.kaliutau24@alumni.imperial.ac.uk}{aliaksei.kaliutau24@alumni.imperial.ac.uk}}\\
  {\tt\small \url{https://github.com/akaliutau/chrestomed}}%
}

\begin{document}
\maketitle

\begin{abstract}
General vision-language models poorly perceive biomedical images, and the MMBU challenge measures this with open-ended questions over 35 imaging submodalities.
We introduce \ours{}, a training methodology to improve domain adaptation. 
We more than doubled a 2B vision-language model's task accuracy on the MMBU development set without changing a single weight in its vision encoder.
\ours{} turns labels, boxes and masks from 43 public biomedical datasets into 109,224 training requests.
On 3,107 public questions, judged task accuracy rose from 16.90\% for the base model to 34.41\% and 35.60\% for the two selected checkpoints.
The released code includes a pipeline that rebuilds the training set from the original datasets.
\end{abstract}

\section{Introduction}
\label{sec:intro}

Vision-language models (VLMs) were designed to answer open-ended questions about arbitrary images, and they indeed show a high score on general-purpose benchmarks~\cite{liu2024mmbench}. However, when it comes to analysing specialized medical imaging, more rigorous tests across different domains reveal substantial weaknesses in visual perception. For example, the MMBU benchmark~\cite{dcunha2026mmbu} finds high error rates for every model it evaluates and concludes that the high accuracy on established benchmarks can mask deficiencies in visual perception and in generalization across domains.

The typical approach in computer vision to handle such kind of problems is to add capacity or specialized structure, for example via specialist encoder, a detection head, or a smart routing over experts. Lower level approaches involves hacking the problem via localization loss or simply using a larger backbone.

On MMBU benchmark most of these additions did not help. We run more than 400 experiments, and almost none of them were able to demonstrate generalization and stability on unseen datasets (\cref{sec:failed}). We argue that the fundamental reason is a vagueness of the ground truth in medical imaging: a label may encode knowledge that the image does not contain, for example, a clinical grade on which doctors disagree~\cite{elmore2015concordance,krause2018grader}. Domain shift and self-contradicting signals can lead to catastrophic forgetting and a method that amplifies and sharpens what the model sees does not help when the missing piece is the answer.

Our attack on the problem is purely data-driven, with focus on quality of training data and carefully curated datasets to include into learning corpus. Our core idea is to teach the model the exam, using a \emph{chrestomathy} approach (a selection of passages compiled to teach a language), slightly inspired by curriculum training approache and OmniMedVQA~\cite{hu2024omnimedvqa}. 

\ours{} is a selection of labelled images from 43 public datasets, recast into the question forms, prompts, vocabulary and modality mix of the benchmark.

Our contributions are two-fold:
\begin{itemize}
    \item \textbf{We formulate a coverage/closure criterion}: an apriori check that separates the questions that model can answer from those it can not; this helps to pick diverse sources that train the most capable model.(\cref{sec:coverage}).
    \item \textbf{We propose a training recipe} that lifts a stock Qwen3-VL-2B-Instruct~\cite{bai2025qwen3vl} from 0.134 to 0.404 in Track~3 key metric with no change to architecture, processor, prompts or decoding (\cref{sec:method,sec:results}).
\end{itemize}

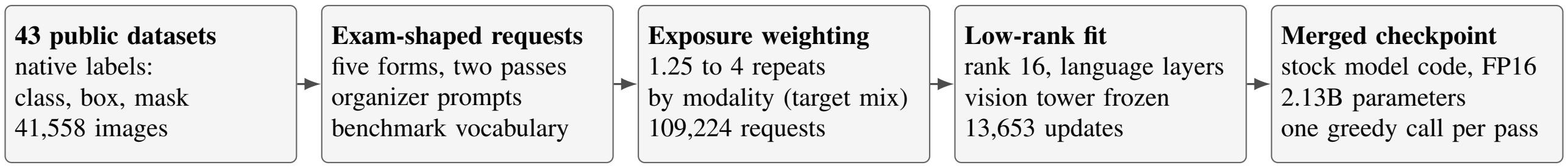
\begin{figure*}[t]
\centering
\begin{tikzpicture}[font=\footnotesize, node distance=2.6mm,
  box/.style={draw=black!60, rounded corners=2pt, align=left, text width=29.5mm, minimum height=17mm, inner sep=3pt, fill=black!4},
  arr/.style={-{Latex[length=1.8mm]}, semithick, draw=black!70}]
\node[box] (a) {\textbf{43 public datasets}\\ native labels:\\ class, box, mask\\ 41,558 images};
\node[box, right=of a] (b) {\textbf{Exam-shaped requests}\\ five forms, two passes\\ organizer prompts\\ benchmark vocabulary};
\node[box, right=of b] (c) {\textbf{Exposure weighting}\\ 1.25 to 4 repeats\\ by modality (target mix)\\ 109,224 requests};
\node[box, right=of c] (d) {\textbf{Low-rank fit}\\ rank 16, language layers\\ vision tower frozen\\ 13,653 updates};
\node[box, right=of d] (e) {\textbf{Merged checkpoint}\\ stock model code, FP16\\ 2.13B parameters\\ one greedy call per pass};
\draw[arr] (a) -- (b); \draw[arr] (b) -- (c); \draw[arr] (c) -- (d); \draw[arr] (d) -- (e);
\end{tikzpicture}
\caption{\textbf{\ours{} in one line.} Everything left of the fit is data preparation; the fit is ordinary low-rank adaptation and the result is a checkpoint with the architecture, processor, chat template and parameter count of the base model.}
\label{fig:overview}
\end{figure*}

\section{Related work}
\label{sec:related}

\paragraph{Medical vision-language models.}
Attempts to apply VLMs to medical domain reasoning have a long history.
LLaVA-Med~\cite{li2023llavamed} carried instruction tuning on image--text pairs~\cite{liu2023llava} to biomedicine, and Med-Flamingo~\cite{moor2023medflamingo} built a few-shot learner from interleaved medical images and text. Medically
pretrained vision features come from contrastive encoders such as BiomedCLIP~\cite{zhang2023biomedclip} and, more recently, MedSigLIP, the encoder of the MedGemma models~\cite{sellergren2025medgemma}.

Our work started with deep analysis of failure modes we identified in OmniMedVQA~\cite{hu2024omnimedvqa}, which assembled a question-answering benchmark from 73 existing medical datasets across 12 modalities and found that medically specialized models scored \emph{below} general ones, which agrees with our comparison of base models. But OmniMedVQA used the labels of existing datasets only as test questions, while we turn them into training requests.

In our initial experiments we adapted a general model, Qwen3-VL~\cite{bai2025qwen3vl}, with LoRA~\cite{hu2022lora}. To determine how the current specialized models perform and to establish a solid baseline, we conducted a series of exploratory comparisons of medically pretrained base and general models (the former scored below before any tuning, and MedSigLIP, the best of seven alternative
encoders, gained less over the model's own vision tower than the margin we had set (more details in \cref{sec:failed}).

\paragraph{Ground truth and shift in medical imaging.}
A large literature documents the two problems we ran into. The first is uncertain
ground truth: doctors often disagree on diagnoses and grades~\cite{elmore2015concordance,krause2018grader}, and the labels of large
public datasets are noisy, partly because they are mined from radiology reports~\cite{oakdenrayner2020exploring,karimi2020noisy}. The second is shift between sites: a model can learn hospital-specific signals that do not transfer to
another hospital~\cite{zech2018variable}, which is a good example of epistemic (or distributional/OOD) issue.
There is evidence that label errors destabilize benchmark rankings even in natural images~\cite{northcutt2021pervasive}.

\paragraph{Variance of fine-tuning.}
In addition to issues above, fine-tuning is also unstable, which makes a single run a weak basis for a claim, and potentially can result in poor reproducibility.
Fits that differ only in the seed can differ widely in downstream behaviour~\cite{dodge2020finetuning}, and models with equal held-out accuracy can behave differently where the training data leave a behaviour unspecified~\cite{damour2022underspecification}.

We identified at least two such behaviours  \Cref{sec:variance}.

\section{Setup}
\label{sec:setting}

\paragraph{Benchmark description.}
The challenge uses the open-ended hard set of MMBU. Each MMBU task is an image + open-ended question from one of five families: whole-image classification, classification of a region marked by a box or by a mask, counting, and detection with a pixel box.
The model is called twice per task.

Pass~1 receives the question and yields the task accuracy $T$; text answers are graded by a judge model and boxes by IoU $\ge 0.5$.

Pass~2 receives no question and asks for the imaging metadata (modality, submodality, specimen, body part, stain, medical domain); the share of matched fields is $C$.

Both tracks build on $S = 0.8\,T + 0.2\,C$:

\begin{align}
\text{Track 2:}\quad & S \cdot (T - T_{\text{base}}), \\
\text{Track 3:}\quad & S \cdot (4.66\text{B}/P)^{0.1},
\end{align}
where $T_{\text{base}}$ is the accuracy of the disclosed starting checkpoint and $P$ the number of parameters loaded for inference.
For our 2.13B model the Track~3 factor is 1.0816.

\paragraph{Data.}
The public development set has 3,107 questions (\cref{tab:main} gives the family sizes). The hidden set has 9,333 tasks. 

\paragraph{Local protocol.}
Since the judged evaluation is costly and prone to instability on a single run, we used a stricter local matcher. We consider a task reply a hit only when its answer equals the reference or a listed equivalent name; in addition, counts must be equal integers, and boxes need IoU $\ge 0.5$; metadata fields are matched the same way.

By definition, $1.0816 \cdot S$ under this matcher is our \emph{local Track~3} score.

It is a conservative proxy: in the one case we measured, the same replies of an
earlier model earned 566 local hits and 771 under the published judging protocol,
with the whole difference in classification.

Every comparison is paired on the same questions; 95\% intervals come from 10,000 bootstrap resamples~\cite{efron1993bootstrap} clustered by question wording.

The public set was never used for training. It was used only for selection: of
the sources, of the recipe and, finally, of the seeds (\cref{sec:variance}).
Every local number in this paper is therefore measured on the set those choices
were made on.

\section{Method}
\label{sec:method}

\subsection{Base model and fit}
Our base is Qwen3-VL-2B-Instruct~\cite{bai2025qwen3vl} (2,127,532,032 parameters).
We train rank-16 LoRA adapters~\cite{hu2022lora} ($\alpha{=}32$, no dropout) on the four attention projections and the three feed-forward projections of the 28 language layers, with the vision tower and all other weights frozen.
Optimization is AdamW~\cite{loshchilov2019adamw} at $2{\times}10^{-4}$ without weight decay, 20 warm-up updates, cosine decay, gradient clipping at 1.0, 8 requests per update and half precision, for one pass over the training set.
One fit takes 13,653 updates, about 5.2 hours on a single 24\,GB L4 GPU.
The adapters are then merged: 196 of the 625 stored tensors differ from the base, none in the vision tower, and the checkpoint loads with the stock model class, processor and chat template.
Inference is one greedy generation per pass with the organizers' prompts and the image at its own size.

\subsection{Exam-shaped supervision from native labels}
\label{sec:exam}
Each source dataset provides an image-level class label, a bounding box or a segmentation mask.
We turn each label into a request in one of the benchmark's question forms (\cref{tab:forms}), in our own wording from fixed templates. The result: a class becomes a whole-image classification question, a box or a mask becomes either a detection question, or a classification question about a region that we draw on the image as a box or an outline ( as the benchmark does)
Every request is rendered through the organizers' system prompt and output-format text, so the model is trained on exactly the turns it is later asked.

The target follows the output format: one rationale line, then one JSON object.
For classification the line names what the image is, \eg \texttt{The image is a dermoscopy of skin.}
For detection the line states the box in the base model's native grounding form, \texttt{label:\ bbox\_2d\ [x1,\,y1,\,x2,\,y2]} on a 0--1000 grid, and the JSON repeats it as the pixel box \texttt{[x,\,y,\,width,\,height]} that the benchmark scores.

No distillation, teacher model or synthetic image is used; rationale lines are templates filled from each dataset's own labels.

\begin{table}[t]
\centering
\small
\begin{tabular}{@{}lrr@{}}
\toprule
Request form & Sources & Requests \\
\midrule
Whole-image classification & 33 & 70,985 \\
Region marked by an outline & 5 & 9,452 \\
Region marked by a box & 2 & 3,437 \\
Detection with a pixel box & 3 & 7,930 \\
Image metadata (Pass~2) & 43 & 17,420 \\
\midrule
Total (41,558 images) & 43 & 109,224 \\
\bottomrule
\end{tabular}
\caption{\textbf{Training requests by form}, after exposure weighting. The training set has no counting request (\cref{sec:variance}).}
\label{tab:forms}
\end{table}

\subsection{The metadata pass and the published vocabulary}
\label{sec:vocab}
Every image also yields a Pass~2 request whose target lists the metadata fields in the vocabulary that the organizers publish for the benchmark.
The base model fails this pass mostly on names: it answers the specimen field with \texttt{unknown}, which earns no credit, and matches the modality on 19.6\% of tasks.
Writing modality and submodality in the published names raised matched metadata from 61.1\% to 75.3\% between two of our panels (\cref{tab:ladder}).

\subsection{Exposure matched to the target mix}
\label{sec:exposure}
The hidden set is heavier in MRI and CT than both the public set and our pool.
Let $p_m$ be the share of modality $m$ among the published hidden-set counts and $q_m$ its share among our distinct requests.
Each request of modality $m$ is repeated
\begin{equation}
r_m = \min\!\big(4,\ \max(1,\ 2\,p_m/q_m)\big)
\end{equation}
times on average, the fractional part being decided by a hash of the request.
This is importance weighting for a known shift in the input mix~\cite{shimodaira2000covariate}, realised by repetition; it uses only aggregate counts.
The factors range from 1.25 (x-ray) to 4 (endoscopy, digital pathology) and turn 55,872 distinct requests into 109,224.

\subsection{Data leak analysis}
Our pipeline validates that no training row contains a benchmark question, answer, metadata record or image; copies of public images found inside source datasets were removed, and official test splits of the sources are not used.
Splits follow the patient, slide or procedure where the source records one.
A set of 686 \emph{held controls} from 26 sources shares no image digest and no patient or source group with any training row.
The sources and their recorded terms are listed in \cref{sec:sources}; because several allow non-commercial use only or require share-alike, the weights are released under CC~BY-NC-SA~4.0.

\section{Results}
\label{sec:results}

\begin{table*}[t]
\centering
\small
\begin{tabular}{@{}lrrrrrr@{}}
\toprule
 & Stock base & Seed 1 & Seed 2 & Seed 3 & Seed 4 & Mean of seeds \\
\midrule
Task hits (of 3,107) & 271 & 878 & 845 & 848 & 899 & 867.5 \\
Task accuracy $T$ (\%) & 8.7 & 28.3 & 27.2 & 27.3 & 28.9 & 27.9 \\
Metadata $C$ (\%) & 26.9 & 75.7 & 75.0 & 74.9 & 75.4 & 75.3 \\
$S = 0.8T + 0.2C$ & 0.1235 & 0.3775 & 0.3676 & 0.3682 & 0.3822 & 0.3739 \\
\textbf{Track 3} (local) & 0.1336 & 0.4083 & 0.3976 & 0.3982 & \textbf{0.4134} & 0.4044 \\
Track 2 (local) & 0 & 0.0738 & 0.0679 & 0.0684 & 0.0772 & 0.0718 \\
\midrule
Whole-image classification (1,807) & 95 & 541 & 548 & 550 & 547 & 546.5 \\
Region marked by a box (353) & 26 & 88 & 89 & 92 & 83 & 88.0 \\
Region marked by a mask (521) & 29 & 96 & 107 & 108 & 111 & 105.5 \\
Counting (207) & 121 & 111 & 65 & 82 & 121 & 94.8 \\
Detection (219) & 0 & 42 & 36 & 16 & 37 & 32.8 \\
\midrule
Held controls, task (\%) & -- & 49.1 & 47.8 & 49.4 & 49.9 & 49.0 \\
 
\bottomrule
\end{tabular}
\caption{\textbf{Public development set, local matcher.} Four fits of the frozen recipe that differ only in the seed, against the untouched base model. The lower block gives task hits per question family (family size in parentheses). Seed~4 is released for Track~3 and seed~1 for Track~2; seed~3 fails the detection check of \cref{sec:variance}.}
\label{tab:main}
\end{table*}

\subsection{Main result}
\Cref{tab:main} compares the untouched base with four fits of the frozen recipe.
Task accuracy triples, from 8.7\% to 27.9\%, and metadata accuracy rises from 26.9\% to 75.3\%.
The metadata gain is mostly vocabulary: modality goes from 19.6\% to 92.7\%, submodality from 24.3\% to 81.3\% and specimen from 0\% to 82.4\%, while body part (61.0\%), medical domain (63.8\%) and stain (30.7\%) remain weak.
The local Track~3 score rises from 0.134 to 0.404 and the Track~2 value from 0 to 0.072.
Accuracy on the held controls is 49\%, far above the public 28\%: the fit learns its sources well, and the benchmark asks for more than they contain (\cref{sec:coverage}).

\begin{table}[t]
\centering
\small
\setlength{\tabcolsep}{3.2pt}
\resizebox{\linewidth}{!}{%
\begin{tabular}{@{}lrrrrrr@{}}
\toprule
 & & \multicolumn{3}{c}{Task $T$ (\%)} & \multicolumn{2}{c}{Metadata $C$ (\%)} \\
\cmidrule(lr){3-5}\cmidrule(l){6-7}
Modality & $n$ & Base & Ours & Hits & Base & Ours \\
\midrule
Optical imaging & 696 & 3.3 & 33.4 & 229--237 & 50.0 & 93.4 \\
Light microscopy & 621 & 3.4 & 28.7 & 175--181 & 12.4 & 63.0 \\
Endoscopy & 576 & 25.3 & 29.8 & 147--203 & 26.0 & 86.9 \\
X-ray & 476 & 10.1 & 38.7 & 173--191 & 30.6 & 76.3 \\
MRI & 254 & 1.6 & 18.4 & 43--50 & 21.6 & 82.5 \\
Fluorescence micr. & 173 & 9.2 & 14.5 & 23--27 & 2.0 & 20.2 \\
Ultrasound & 104 & 6.7 & 6.2 & 5--7 & 3.8 & 61.6 \\
CT & 96 & 3.1 & 15.9 & 13--19 & 34.2 & 79.0 \\
Electron microscopy & 42 & 0.0 & 0.0 & 0--0 & 13.3 & 26.2 \\
Clinical photography & 30 & 0.0 & 16.7 & 5--5 & 20.8 & 52.7 \\
Digital pathology & 30 & 10.0 & 2.5 & 0--1 & 11.9 & 48.6 \\
\midrule
All questions & 3,107 & 8.7 & 27.9 & 845--899 & 26.9 & 75.3 \\
 
\bottomrule
\end{tabular}}
\caption{\textbf{By modality}, public development set. ``Ours'' is the mean of four seeds and ``Hits'' their range. Nine questions with a mixed modality label are omitted. Electron microscopy and clinical photography have no training source.}
\label{tab:modality}
\end{table}

\Cref{tab:modality} shows where the gain is.
It is large where the sources carry the labels the benchmark asks for (x-ray, optical imaging, light microscopy) and absent elsewhere: ultrasound stays at 6\% although the panel holds 2,422 ultrasound requests, and digital pathology (30 questions) falls below the base.
Endoscopy looks strong for the base largely because most counting questions are endoscopic and the base answers them with its prior (\cref{sec:variance}).

\begin{figure*}[t]
\centering
\includegraphics[width=\linewidth]{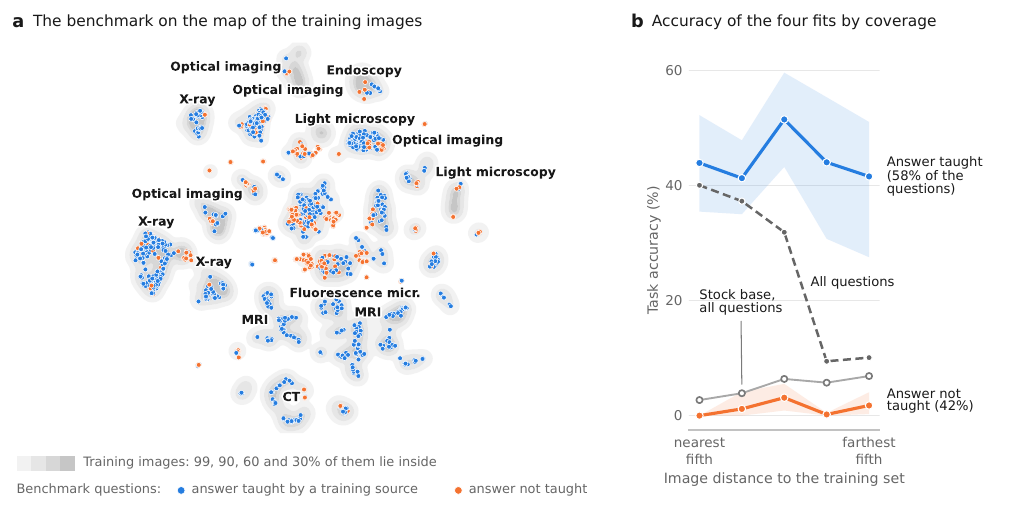}
\caption{\textbf{Accuracy follows the taught answers, not the nearness of the images.} \textbf{(a)}~The 42,244 training images and the public questions in the image space of the model: the mean visual token of the frozen vision tower, projected to the plane with UMAP~\cite{mcinnes2018umap}. Grey shades enclose 99, 90, 60 and 30\% of the training images, and islands of at least 1,000 images carry the modality of their images. Each dot is one of the 2,681 public questions outside counting and detection, blue when its reference answer occurs among the training answers and orange when it does not. \textbf{(b)}~Task accuracy (mean of four fits) against the cosine distance of a question's image to its five nearest training images, in fifths of the questions, with 95\% intervals over question wordings. Questions are weighted by the ratio of private to public questions of their modality. Over all questions accuracy falls with distance because the share of taught answers falls from 90\% to 22\%; within either group it does not depend on distance.}
\label{fig:coverage}
\end{figure*}

\subsection{Coverage}
\label{sec:coverage}
The uneven gain has one explanation, which appears when the public set is split by the origin of its questions.
The 3,107 questions form 230 clusters that share modality, submodality and topic.
To quantify the coverage, we use the following definitions.
We call a cluster \emph{closed} when one of the 43 sources is its dataset or teaches its label names, and we weight every question by the ratio of private to public questions of its modality, which assumes that a modality holds the same clusters in both sets.

The 72 covered clusters hold about half of the private set.
On their 1,454 questions outside counting the fits answer 46.9\% correctly against 4.1\% for the base, close to the 49\% of the held controls.
On the 1,446 questions of the other 158 clusters the fits score 6.3\% and the base 6.2\%: 90.8 hits against 90.
Outside counting, the whole task gain therefore lies in covered clusters; what the model learns about 43 datasets does not carry over to the next one.
The metadata pass behaves differently and rises on uncovered clusters too, from 22\% to 68\% (32\% to 83\% on covered ones).
This fits the account of \cref{sec:failed}: the names of modalities, stains and body parts are shared across datasets, whereas a task answer is a convention of its source.

Coverage was assigned by us, with the scores in view.
A rule that needs no judgement, under which a cluster is covered when at least half of its reference answers are label names taught by a source of the same modality, agrees on 217 of the 230 clusters and separates 47.3\% from 6.4\%.
Accuracy is 3\% where no name matches, 17\% where fewer than half match and 50\% where four fifths or more do.

A measurement that uses no clusters gives the same split and rules out a second kind of coverage (\cref{fig:coverage}).
We embed the 42,244 training images and the public images with the frozen vision tower, take for each public image the mean cosine distance to its five nearest training images, and call a question \emph{taught} when its reference answer or a listed alias occurs among the training answers.
Of the 2,681 questions outside counting and detection of anomalies in images, the taught ones (58\% under the modality weights) are answered at 44.2\% and the others at 1.3\%, below the 5.2\% of the base.
Accuracy falls from 40\% in the nearest fifth of image distance to 10\% in the farthest, but only because taught answers become rare, 90\% of the questions against 22\%.

Images that resemble those of the benchmark do not help the model with an answer it was not taught; we measured one image space and one distance.

Coverage is necessary but is not sufficient: the covered clusters still account for the largest block of missed private questions, 28.5\% of the set, and the 21 clusters covered by RadImageNet~\cite{mei2022radimagenet} reach 22\% against 51\% for the 51 covered by other sources.

Only 17 of the 230 public clusters hold a single question, so if the private set draws its clusters as the public set does, a Good--Turing estimate~\cite{good1953population} puts under 1\% of private questions in clusters that the public set does not show.

\subsection{How the recipe was reached}
\label{sec:ladder}

\begin{table}[t]
\centering
\small
\setlength{\tabcolsep}{3.5pt}
\resizebox{\linewidth}{!}{%
\begin{tabular}{@{}lrrrr@{}}
\toprule
Training set & Requests & Hits & $C$ (\%) & Track 3 \\
\midrule
Small panel & 5,760 & 566 & 60.9 & 0.289 \\
Wide (30 sources) & 36,864 & 722 & 61.1 & 0.333 \\
All (43 sources, vocab.) & 55,960 & 758 & 75.3 & 0.374 \\
Core (no counting), 2 seeds & 55,872 & 805, 826 & 75.5 & 0.387, 0.394 \\
Core, each request twice & 111,744 & 841 & 75.3 & 0.397 \\
\textbf{\ours{}} (weighted), 4 seeds & 109,224 & 845--899 & 75.3 & \textbf{0.404} \\
\bottomrule
\end{tabular}}
\caption{\textbf{Recipe development}, local matcher, public set. Model, adapter, optimizer and prompts are identical in every row; only the rows of the training set change. The last row is the mean of the four seeds of \cref{tab:main}.}
\label{tab:ladder}
\end{table}

\Cref{tab:ladder} lists the full-size fits in the order they were run, with the model and the optimizer unchanged throughout.
Three steps carry the gain.
\textbf{(i) Size with clean data.} Going from a 5,760-request panel to 36,864 requests of 30 screened sources adds $+0.044$ \ci{+0.020}{+0.067}.
Pilots of 100 to 700 updates had not resolved effects of 0.010; the effect appeared only at full size.
\textbf{(ii) Coverage and vocabulary.} Thirteen more sources and the published metadata names add $+0.041$ \ci{+0.008}{+0.073}, of which the metadata pass alone rises by 14 points.
\textbf{(iii) Exposure.} \ours{} over the two Core seeds is $+0.022$ \ci{+0.006}{+0.037} and $+0.014$ \ci{+0.001}{+0.029} for its first seed.
A control that sees every Core request twice separates the two ingredients of this step: outside counting, the added updates carry about three quarters of the gain and the modality weighting one quarter, and neither part is resolved alone at one seed.
The weighted fits score 22 and 30 more optical-imaging hits than this control.

One step removes data: 87 counting requests inside the 55,960 set the model's counting answers to ``3'' and halved public counting, from 96 to 52 of 207 hits; without them counting returns to 98.

\subsection{Model size and Track~2}
The same panel on Qwen3-VL-4B-Instruct (4.44B parameters, one seed) scores 808 hits against 805 and 826 for the 2B seeds; $S$ changes by $+0.003$ \ci{-0.036}{+0.033}.
With its smaller size factor the 4B fit reaches 0.362 on Track~3 against 0.387 and 0.394.
It also loses on Track~2 (0.053 against 0.063), because the untouched 4B base already scores 350 hits against 271: under $S\cdot(T - T_{\text{base}})$ a stronger base must be paid back before it earns anything.
We therefore enter the 2B model in both tracks, with two separately trained checkpoints.

\section{What did not work, and why}
\label{sec:failed}

\begin{table*}[t]
\centering
\small
\setlength{\tabcolsep}{4pt}
\resizebox{\textwidth}{!}{%
\begin{tabular}{@{}llll@{}}
\toprule
 & Approach & Compared with & Change in points {\footnotesize[95\% interval]} \\
\midrule
\multirow{6}{*}{\rotatebox{90}{\footnotesize Vision capacity}}
 & Second encoder (DINOv2-S~\cite{oquab2024dinov2}) joined by a bridge & LoRA, equal data & H $-0.0$ \ci{-1.4}{+1.3}; equal to a placebo connector \\
 & DINOv2 features injected into the patch embeddings & LoRA, equal data & H $-2.5$ \ci{-4.4}{-0.6} \\
 & Adapters in the vision tower & language LoRA & H $+1.7$ \ci{-0.4}{+3.8}; P $-4.3$ \ci{-8.2}{-0.5} \\
 & Eight frozen encoders together (incl.\ MedSigLIP), read-out & native tower & H $+1.0$ \ci{-2.0}{+4.1}; best single $+3.7$ \ci{+0.5}{+7.0} \\
 & Untrained MedGemma-4B~\cite{sellergren2025medgemma} as the base & untrained Qwen3-VL-2B & P $-4.5$ \ci{-8.1}{-0.9} \\
 & 4B base, same data (\cref{sec:results}) & 2B base & $S$ $+0.3$ \ci{-3.6}{+3.3}; Track 3 $-2.5$ to $-3.2$ \\
\midrule
\multirow{3}{*}{\rotatebox{90}{\footnotesize Structure}}
 & Four routed low-rank experts, learned router & one adapter & H $+0.4$ \ci{-1.4}{+2.2}; gates stay uniform \\
 & Experts routed by a domain recognizer & language LoRA & H $-2.3$ \ci{-4.2}{-0.5}; P $-4.1$ \ci{-7.5}{-0.9} \\
 & Saliency head on visual tokens, trained on boxes & language LoRA & H $-0.9$ \ci{-2.3}{+0.5}; P $-1.6$ \ci{-4.3}{+0.9} \\
\midrule
\multirow{3}{*}{\rotatebox{90}{\footnotesize Objective}}
 & Loss aligning the question state to the annotated region & ordinary tuning & H $-18.0$ \ci{-26.1}{-9.5} \\
 & Answer-balanced sampling & unbalanced & H $-3.0$ \ci{-5.6}{-0.4} \\
 & Class descriptions as the rationale before the answer & same rows without them & P $-7.5$ \\
\midrule
\multirow{2}{*}{\rotatebox{90}{\footnotesize Size}}
 & Removing 13 decoder layers (1.47B) and healing & LoRA, 2B & H $-13.2$ \ci{-15.7}{-10.9}, bonus included \\
 & SmolVLM-500M~\cite{marafioti2025smolvlm} & LoRA, 2B & H $-4.1$ \ci{-6.4}{-1.8}, bonus included \\
\midrule
\multirow{3}{*}{\rotatebox{90}{\footnotesize Data}}
 & Four times the images per covered source & same sources & H $+3.5$ \ci{+1.3}{+5.7}; P $-1.5$ \ci{-3.9}{+0.9} \\
 & Brain MRI source from 48 to 2,048 images & Core & held 37 $\to$ 69 of 80; public 1 $\to$ 3 of 80 \\
 & 87 counting requests in a 55,960-request set & same set without them & public counting 98 $\to$ 52 of 207 \\
\bottomrule
\end{tabular}}
\caption{\textbf{Representative retired approaches.} Changes are against a matched control with paired 95\% intervals, in score points (100 $\times$ the Track~3 score); the alignment loss and the data rows are in points of task accuracy or in hits. H: held images of the training sources; P: public development sample. The upper four blocks are exploratory screens of 400 to 3,200 updates on 8 to 22 sources with an earlier 448-pixel input path, mostly one seed; the control itself moved 2.4 points across three seeds.}
\label{tab:failed}
\end{table*}

Before the recipe of \cref{sec:method} we tried standard CV approaches.
\Cref{tab:failed} gives representative cases from an archive of more than 400 failed approaches; each was compared with a matched control under a threshold fixed in advance.

We formulate our findings in the following theses.

\paragraph{Visual capacity is not the bottleneck.}
A second encoder added nothing over a placebo connector of equal size.
No frozen encoder, medical or general, passed our bar against the native tower as a read-out of the training sources; the best one alone gained 3.7 points and all eight together 1.0.
The native tower already identifies the source dataset of 99.4\% of held images, so a domain recognizer has nothing to add, and experts routed by one did worse than a single adapter.
A medically pretrained base scored below the general 2B model before any tuning, and a 4B base matched the 2B model after tuning (\cref{sec:results}).
Compression of big models does not help: it loses more than the parameter surplus can return.

\paragraph{Localization does not buy recognition.}
Supervising where to look, through a saliency head or a region-alignment loss, never raised ordinary answers, and the alignment loss cost 18 points of accuracy.
Earlier cascades of detectors, verifiers and crops, which the rules exclude in any case, showed the same pattern across sites: the gain of a fracture model at one hospital did not carry to a second, and an MRI read-out missed all 24 scans of an acquisition type it had not seen, in line with~\cite{zech2018variable}.

\paragraph{The ground truth is vague.}

\emph{(1) An answer is often a convention of its source.}
When we added a second brain-MRI source beside a tumour-type source, all 16 public tumour questions were answered in the second source's label list and none was credited, against 14 before; the final panel leaves that group out.
On 15 public CT questions about the thoracoabdominal region the model invents labels such as ``thoracic normal'' and uses neither of the two label lists it was taught.
Optical images were named with an accepted technique at the wrong level of the benchmark's modality hierarchy until the hierarchy itself was taught.

\emph{(2) Some answers are not in the pixels.}
Of the 80 public brain-MRI questions, 27 ask for MGMT promoter status, a molecular marker established by a tissue assay, and only 4 ask for a label our source carries; raising held accuracy on that source from 37 to 69 of 80 moved the public questions from 1 to 3.
Clinical grades are boundaries on which readers disagree: correct answers of the lowest knee osteoarthritis grade fell from 20 to 0 of 32 in a longer fit, and tripling the patients restored 2.
In chest radiographs one pair of findings, consolidation against effusion, explained 79\% of a ranking change.

\emph{(3) Credit depends on the grader (potentially a weak flaw).}
The same replies earn 566 hits under exact and alias matching and 771 under the published judge.
Three other language models used as the judge recovered only 45 to 50 of 85 answers that the reference judge accepts as equivalent, which would move the Track~3 score by 0.023 to 0.032, more than most training interventions we tested.
Quantities are credited only when exact: count replies that correlate 0.91 with the true cell count were exact on 4 of 54 questions, and a constant ``2'' scores 59\% of the public instrument counts against 61\% for a fit with 1,190 counting rows.

\emph{(4) Validation is unreliable.}
Held-out accuracy on the training sources, the standard signal of the field, rose in interventions that left the benchmark flat or lower (\cref{tab:failed}, data rows); it is highest for the twice-repeated Core fit, which is not the best model.
A training-side criterion picked the better public score in 21 of 30 comparisons.
Two fits of one recipe agree on 688 credited answers and differ on 255.

\section{Seed variance and checkpoint selection}
\label{sec:variance}

The four seeds of \cref{tab:main} span 54 task hits, yet outside counting and detection they agree within 25 (725, 744, 750 and 741 hits).
The spread comes from two habits that a fit draws by chance (\cref{tab:habits}).

\begin{table}[t]
\centering
\small
\setlength{\tabcolsep}{3.6pt}
\resizebox{\linewidth}{!}{%
\begin{tabular}{@{}lrrrrr@{}}
\toprule
 & Base & S1 & S2 & S3 & S4 \\
\midrule
Counting replies ``2'' / ``3'' & 135/29 & 90/67 & 41/109 & 71/97 & 117/54 \\
Counting hits (207) & 121 & 111 & 65 & 82 & 121 \\
\midrule
Box replies in grounding form & 0 & 209 & 191 & 136 & 190 \\
Detections (219) & 0 & 42 & 36 & 16 & 37 \\
\midrule
Final training loss & -- & 0.061 & 0.054 & 0.042 & 0.048 \\
\bottomrule
\end{tabular}}
\caption{\textbf{Two reply habits} of the four seeds. The reference count is ``2'' on 104 and ``3'' on 47 of the 207 counting questions. Neither habit shows in the training loss or in the held controls (\cref{tab:main}).}
\label{tab:habits}
\end{table}

\paragraph{The counting prior.}
The training set has no counting request, so a count comes from a prior that the fit leaves free~\cite{damour2022underspecification}.
A fit answers mostly ``2'' or mostly ``3''; the reference is ``2'' on half of the public questions, so the first kind scores 98 to 121 and the second 65 to 83 over all seven full-size fits we ran.
The swing between two seeds, 46 hits or 0.013 Track~3, equals the whole gain of exposure weighting.
Teaching counts did not fix it: small samples set the prior wrongly (\cref{sec:ladder}), and larger ones did not beat a constant (\cref{sec:failed}).

\paragraph{The reply form on box questions.}
A box is credited only when the reply opens with the grounding line; replies that open with the classification sentence earned 0 credits in 262 cases across four earlier fits.
The number of the 219 box questions answered in grounding form varies from 136 to 210 between fits.
Seed~3 opened 83 box replies with the caption line, mostly on chest radiographs, brain MRI and ultrasound, and lost more than half of its detections.

\paragraph{A selection rule fixed in advance.}
Since neither habit is visible in the loss, we check each checkpoint per family.
Before any new seed was scored we wrote down the rule: a checkpoint is valid with metadata of at least 74.5\%, at least 24 detections, at least 210 of the 219 box questions answered with a box, held controls of at least 45\%, and an exported folder that repeats the scored answers; valid checkpoints are ranked by local Track~3, the first for Track~3 and the second for Track~2; only the final update of a fit is a candidate; training stops once two valid checkpoints reach 0.404.
Seeds~3 and~4 were scored under this rule.
Seed~3 fails the detection check; seed~4 is released as \texttt{ChrestoMed-VL-2B-470} for Track~3 and seed~1 as \texttt{ChrestoMed-VL-2B-459} for Track~2.
They differ by 21 hits, $+0.005$ \ci{-0.007}{+0.017}, and are not separable on the public set.
The two released checkpoints are the best two of four on the set that selected them; an unselected fit is expected near the mean, 0.404, and the counting advantage transfers to the hidden set only as far as its counts are distributed like the public ones.

\section{Release verification and reproducibility}
\label{sec:release}

\paragraph{The released file answers as the scored model.}
Scores were measured with adapters merged in memory and batched generation.
For each released checkpoint the merged FP16 \texttt{safetensors} folder was reloaded with stock classes and reproduced all 3,107 scored replies in both passes.
It was then served the way the organizers serve it (\cref{tab:runners}): one request at a time under \texttt{transformers}, and under vLLM~\cite{kwon2023vllm}.
The three runners agree within 0.001 local Track~3.
One request at a time takes 1.25\,s for Pass~1 and 3.69\,s for Pass~2 on an L4 with 4.1\,GiB of GPU memory; vLLM answers both passes in 0.10\,s per question.

\begin{table}[t]
\centering
\small
\setlength{\tabcolsep}{3.4pt}
\begin{tabular}{@{}llrrr@{}}
\toprule
 & Runner & Same answer & Hits & Track 3 \\
\midrule
\multirow{3}{*}{\rotatebox{90}{\footnotesize Seed 4}}
 & batched, as scored & -- & 899 & 0.4134 \\
 & one request at a time & 98.7 / 99.9 & 899 & 0.4133 \\
 & vLLM 0.35.0 & 98.6 / 99.8 & 899 & 0.4133 \\
\midrule
\multirow{3}{*}{\rotatebox{90}{\footnotesize Seed 1}}
 & batched, as scored & -- & 878 & 0.4083 \\
 & one request at a time & 99.0 / 99.9 & 875 & 0.4075 \\
 & vLLM 0.35.0 & 98.1 / 99.7 & 876 & 0.4077 \\
\bottomrule
\end{tabular}
\caption{\textbf{Runner invariance} of the two released checkpoints on the public set. ``Same answer'' is the share of requests (Pass~1 / Pass~2, \%) whose committed answer equals that of the scored run.}
\label{tab:runners}
\end{table}

\paragraph{Code availability.}
The source code of the pipeline (both training and inference) can be found here \url{https://github.com/akaliutau/chrestomed}.
It holds the training manifest, 109,224 requests in training order with each image named by its SHA-256, and for every prepared image the original tasks it is built from and one recorded preparation.
The pipeline rebuilds the prepared images. All images are available for free, but some are behind access gate (requires to accept the TnC and the license.)

\paragraph{Official-protocol evaluation.}
We evaluated the untouched Qwen3-VL-2B-Instruct base and both frozen checkpoints with vLLM~0.35.0 under identical greedy settings.
We graded committed text answers with Claude Sonnet~5 using the published prompt and scored detection by maximum pairwise IoU $\geq 0.5$.
Unparsed replies received zero credit for that pass.
The exact metadata grader was unavailable, so $C$ uses local matching.
We report estimates on the same 3,107 questions used to select two of four seeds, with the assignment fixed before judging.
The Track~2 estimate for seed~1 was 0.0747 (95\% interval [0.0470, 0.1061]) and the Track~3 estimate for seed~4 was 0.4710 (95\% interval [0.4223, 0.5167]).
We resampled question wordings in 10,000 paired bootstrap draws.

\begin{table}[t]
\centering
\small
\setlength{\tabcolsep}{3pt}
\begin{tabular}{lrrrrr}
\toprule
Model & $T$ (\%) & $C$ (\%) & $S$ & Track 2 & Track 3 \\
\midrule
Base & 16.90 & 26.84 & 0.1889 & -- & 0.2043 \\
Seed 1 & 34.41 & 75.69 & 0.4266 & \textbf{0.0747} & 0.4614 \\
Seed 4 & 35.60 & 75.33 & 0.4354 & 0.0814 & \textbf{0.4710} \\
\bottomrule
\end{tabular}
\caption{Public development estimates with judged task answers and local metadata matching. Bold entries mark the preassigned track for each checkpoint.}
\label{tab:judged-public}
\end{table}             

\section{Limitations}
\label{sec:limits}

All scores but the bound above come from a local matcher on the public set, which also selected the recipe and the seeds.
Four seeds are a small sample for the rate of either reply habit.
The model was trained and measured on images of about 512 pixels on the longer side.
Counting is untrained, and ultrasound, electron microscopy, fluorescence and digital pathology questions are mostly answered wrongly.
The coverage analysis rests on our own assignment of clusters to datasets and on the assumption that a modality holds the same clusters in the private set as in the public one.
Our account of vague ground truth is an interpretation of negative results, many of them single-seed screens; it explains why they failed together, and it is not a controlled test of each mechanism.
The training terms are those recorded when each source was obtained and restrict the weights to non-commercial research.
The model is not a medical device and must not be used for diagnosis or any clinical decision.

\section{Conclusion and Future Work}

We presented a way to build a training set from public labelled datasets, and a simple check that tells in advance which questions the trained model can answer. With frozen base layers of the model, this training data alone tripled the task accuracy of a stock 2B vision-language model on the MMBU development set. The gain has a spike at where the correct answer was in the training data: the model is right 44\% of the time, and where it was not, about 1\%.

On this benchmark a small vision-language model behaved more like a reference book than like a reader who has learned to see and can then reason about new images: it answered what had been entered into it and little else. Neither a second vision encoder, nor a larger model, nor familiar-looking images helped; adding datasets that teach new answers did. If this holds beyond our setup, building such a model is closer to compiling an encyclopedia than to training a general skill: progress is measured by which answers the model contains, and coverage can be planned and checked like the contents of a book. 

In a field where labels are noisy and data shift from site to site, this has one practical advantage: one can say in advance which questions the model can reliably answer - outside its coverage it is almost always wrong. For medical AI safety, treating model capabilities as an auditable catalog rather than an assumed skill enables pre-deployment coverage checks, explicit scope boundaries, and clearer accountability when a site falls outside training support.

{
    \small
    \bibliographystyle{ieeenat_fullname}
    \bibliography{refs}
}

\clearpage
\appendix
\section{Training sources}
\label{sec:sources}

\begin{table}[h]
\centering
\scriptsize
\setlength{\tabcolsep}{3pt}
\begin{tabular}{@{}llcr@{}}
\toprule
Source & Forms & Terms & Requests \\
\midrule
\multicolumn{4}{l}{\emph{Computed tomography} (6,705 requests)} \\
\quad RadImageNet, CT abdomen~\cite{mei2022radimagenet} & C & R & 5,502 \\
\quad RadImageNet, CT lung~\cite{mei2022radimagenet} & C & R & 1,203 \\
\multicolumn{4}{l}{\emph{Digital pathology} (316 requests)} \\
\quad PatchCamelyon~\cite{veeling2018pcam} & C & P & 316 \\
\multicolumn{4}{l}{\emph{Endoscopy} (18,991 requests)} \\
\quad CholecInstanceSeg~\cite{alabi2025cholecinstanceseg} & M & NC & 636 \\
\quad DSAD, organ boxes~\cite{carstens2023dsad} & D & A & 4,192 \\
\quad DSAD, organ outlines~\cite{carstens2023dsad} & M & A & 6,776 \\
\quad Endoscapes2023~\cite{murali2023endoscapes} & -- & NC & 88 \\
\quad Kvasir v2~\cite{pogorelov2017kvasir} & C & R & 2,400 \\
\quad Otoscopic Image Dataset & C & P & 388 \\
\quad PitVQA~\cite{he2024pitvqa} & C & NC & 4,511 \\
\multicolumn{4}{l}{\emph{Fluorescence microscopy} (4,563 requests)} \\
\quad BBBC039v1~\cite{caicedo2018nuclei,ljosa2012bbbc} & -- & P & 37 \\
\quad HEp-2 cells (ICPR 2014)~\cite{hobson2015hep2} & C & P & 4,526 \\
\multicolumn{4}{l}{\emph{Light microscopy} (21,214 requests)} \\
\quad Amyloid-$\beta$ plaque tiles~\cite{tang2019amyloid} & C & A & 1,101 \\
\quad BCCD, cell boxes & D & A & 1,892 \\
\quad BCCD, marked cells & B & A & 1,183 \\
\quad BreaKHis~\cite{spanhol2016breakhis} & C & R & 206 \\
\quad HuSHeM~\cite{shaker2017hushem} & C & SA & 268 \\
\quad Kather texture 2016~\cite{kather2016texture} & C & A & 2,559 \\
\quad MHSMA~\cite{javadi2019mhsma} & C & SA & 5,533 \\
\quad NCT-CRC-HE~\cite{kather2019nctcrc} & C & A & 4,015 \\
\quad PanNuke, fold 1~\cite{gamper2019pannuke} & M & NC & 287 \\
\quad PBC blood cells~\cite{acevedo2020pbc} & C & A & 3,993 \\
\quad SIPaKMeD~\cite{plissiti2018sipakmed} & C & R & 177 \\
\multicolumn{4}{l}{\emph{Magnetic resonance imaging} (20,656 requests)} \\
\quad BRISC 2025 & C & A & 206 \\
\quad RadImageNet, MRI abdomen~\cite{mei2022radimagenet} & C & R & 4,933 \\
\quad RadImageNet, MRI ankle and foot~\cite{mei2022radimagenet} & C & R & 4,588 \\
\quad RadImageNet, MRI hip~\cite{mei2022radimagenet} & C & R & 2,835 \\
\quad RadImageNet, MRI knee~\cite{mei2022radimagenet} & C & R & 3,580 \\
\quad RadImageNet, MRI shoulder~\cite{mei2022radimagenet} & C & R & 2,711 \\
\quad RadImageNet, MRI spine~\cite{mei2022radimagenet} & C & R & 1,803 \\
\multicolumn{4}{l}{\emph{Optical imaging} (19,634 requests)} \\
\quad APTOS 2019 & C & R & 4,039 \\
\quad IDRiD~\cite{porwal2018idrid} & M & A & 543 \\
\quad ISIC 2019~\cite{tschandl2018ham10000,codella2017isic,codella2019isic,hernandezperez2024bcn20000} & C & NC & 4,020 \\
\quad JSIEC~\cite{cen2021jsiec} & C & SA & 1,898 \\
\quad OCT2017~\cite{kermany2018} & C & A & 5,503 \\
\quad PAD-UFES-20~\cite{pacheco2020padufes} & C & A & 2,526 \\
\quad PALM & C & P & 928 \\
\quad RFMiD~\cite{pachade2021rfmid} & C & A & 177 \\
\multicolumn{4}{l}{\emph{Ultrasound} (2,422 requests)} \\
\quad BUSI~\cite{aldhabyani2020busi} & C & A & 2,139 \\
\quad FETAL\_PLANES\_DB~\cite{burgos2020fetal} & C & A & 283 \\
\multicolumn{4}{l}{\emph{X-ray} (14,723 requests)} \\
\quad ChestX-Det~\cite{lian2021chestxdet,wang2017chestxray} & BMD & P & 8,832 \\
\quad Kermany chest radiographs~\cite{kermany2018} & C & A & 3,164 \\
\quad Knee OA, KL grades & C & A & 2,727 \\
 
\midrule
43 sources & & & 109,224 \\
\bottomrule
\end{tabular}
\caption{\textbf{The 43 training sources} by modality, with training requests after exposure weighting. Forms: C whole-image classification, B region marked by a box, M region marked by an outline, D detection, -- metadata only; every source also yields metadata requests. Terms as recorded when the source was obtained: P permissive, A attribution, SA share-alike, NC non-commercial, R research use or custom terms. The table is a disclosure and not a statement of rights; the code repository gives the copy read, the split and the steps to obtain each source.}
\label{tab:sources}
\end{table}

\end{document}